**ORIGINAL PAPER** **Open Access**

# Bus travel time prediction in mixed traffic: a multisource big data approach with multiple modelling strategies

Yaiza Montero-Lamas[1], Alberto Fernandez[2], Marcos Gestal[3], Margarita Novales[1*] and Alfonso Orro[1]

## Abstract

This study examines the prediction of bus travel times within urban corridors, using an extensive dataset from transit management databases and on-street sensors. The analysis focuses on a range of variables, including corridor configuration, general traffic conditions, and intrinsic bus transit factors. Employing Multiple Linear Regression (MLR), Artificial Neural Networks (ANN), Support Vector Regression (SVR), and Random Forest (RF), bus travel times are modelled across four distinct urban corridors in A Coruña, Spain, considering dynamic variables like traffic flow rate, general travel time, and average stream patronage per bus stop, with patronage showing the strongest influence on bus travel time in three of the four corridors, similar to the sum of all general traffic variables. Furthermore, these models are applied to a joint dataset encompassing all corridors, incorporating static variables such as bus stops per kilometre, and, for the first time in the field, the percentage of corridors with adjacent parking and percentage with one lane, both considered as an interaction. This allows predictions of bus travel time changes due to corridor modifications and travel times for new bus routes in unserved areas. Findings reveal that, for our dataset, none of the three ML approaches has consistently proven to be preferable in bus travel time predictions, while MLR provides competitive results, balancing accuracy and interpretability despite its flexibility constraints. The study underscores the importance of selecting models based on data range and transit context, advocating for simplicity in constrained scenarios. This developed methodology provides a valuable planning tool for transport agencies, adaptable to other urban contexts, and highlights the benefits of optimising corridor configurations to enhance bus travel time performance.

*Correspondence:
Margarita Novales
margarita.novales@udc.es

[1]Group of Railways and Transportation Engineering, Universidade da Coruña, ETS Ingeniería de Caminos, Canales y Puertos, CITEEC Campus de Elviña, A Coruña 15071, Spain

[2]Group of Artificial Neural Networks and Adaptive Systems, Universidade da Coruña, Facultad de Informática, Campus de Elviña, A Coruña 15071, Spain

[3]Group of Artificial Neural Networks and Adaptive Systems, Universidade da Coruña, Facultad de Informática, CITIC, Campus de Elviña, A Coruña 15071, Spain

# 1 Introduction

Studying and quantifying the factors that affect bus travel time (BTT) across different corridors is a priority to reduce travel times, and thus, to enhance the attractiveness of bus transit, especially for potential non-captive travellers. By understanding key factors influencing urban bus transit, we can identify the most impactful investments and improvements. This prioritisation helps transit agencies to achieve significant reductions in BTT across urban corridors, thereby improving the bus performance.

Urban BTT is influenced by a multitude of factors, including internal transit operations, corridor characteristics, and traffic conditions. Figure 1 summarises this conceptual framework. The background colours are used to distinguish broad groups of BTT influencing factors: static variables (light yellow), which include corridor and infrastructure characteristics, as well as fixed public transport attributes (number of bus stops), and dynamic variables (light grey), which represent time-varying public transport and general traffic conditions. The shaded orange area highlights BTT as the outcome potentially affected by these factors.

Mixed-traffic conditions can substantially slow bus speeds, especially during congestion periods. While many studies have focused on short-term BTT predictions under mixed-traffic conditions using bus-based data, few have integrated real-time traffic data at a high level of spatial and temporal granularity, capturing the surrounding traffic conditions at the exact moment of the bus journey and their influence on BTT [18, 39, 40]. BTT may also be affected by internal transit factors, such as the time for passenger boarding and the payment method. Furthermore, specific corridor configurations influence not only BTT but also how other factors, such as traffic flow or general travel time, affect bus performance. Despite their importance, these corridor-specific variables have received limited attention in the literature, creating a gap in understanding their influence on BTT alongside other predictors.

This study addresses these gaps by analysing highly granular real-time traffic data, processed at 1- and 3-minute intervals, along with other infrequently used predictors. A novel empirical modelling framework is introduced, combining static and dynamic variables to comprehensively analyse their impact on BTT. This innovative framework not only fills gaps in the field but also provides valuable insights for improving urban transit planning and operations.

In addition, across the literature, BTT has been modelled using a range of approaches. This study investigates how the predictive performance of traditional interpretable models compares with advanced machine learning (ML) techniques when using high-resolution multisource data. In the specific field of BTT prediction based on corridor variables, transit data, and the dynamic general traffic situation, no studies have been found comparing the performance of Multiple Linear Regression (MLR) against ML techniques.

In this study, an MLR model is applied to analyse the individual impact of each variable, providing interpretability and insights into their influence. In addition, other methods, such as Artificial Neural Network (ANN), Support Vector Regression (SVR), and Random Forest (RF), are used to model the same dataset, allowing a comparative analysis of their predictive performance. Our novel application not only evaluates the advanced ML methods against traditional MLR models but also serves as a highly useful tool for urban transit planning. It enables the prediction of future bus speeds in existing corridors under changing traffic conditions or corridor modifications. Furthermore, it enables BTT estimations for corridors not currently served by buses, aiding strategic decision-making.

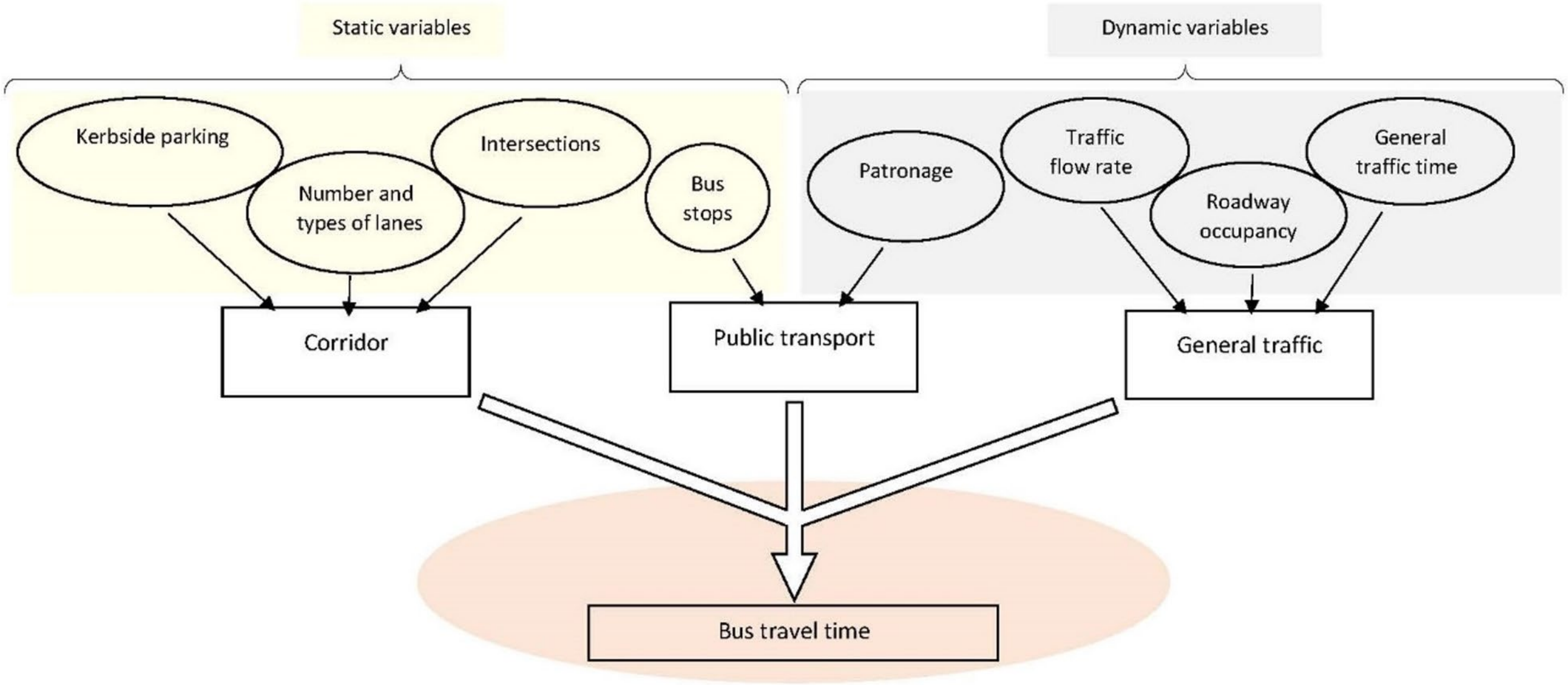

**Fig. 1** Variables influencing bus travel time considered in this study

The remainder of this paper is organised as follows: Sect. 2 contains the literature review; Sect. 3 outlines the methodological framework; Sect. 4 presents a case study and the analysed corridors; Sect. 5 details the data collection, processing, and variable definitions; Sect. 6 explains the model fitting and implementation; Sect. 7 presents the results; Sect. 8 contains the discussion and limitations; and Sect. 9 provides the conclusions and recommendations.

## 2 Literature review

This study conducts an in-depth literature review on the factors affecting BTT in mixed-traffic corridors and the methodologies used for predicting these times, with a particular focus on the impact of general traffic. The review aims to provide a comprehensive understanding of the current state of research in this area, exploring various analytical approaches and models, including MLR and advanced ML techniques. Table 1 provides a summary of the explanatory variables, data sources, and methodologies used in related previous studies that have considered general traffic data in their BTT predictions. The table highlights the lack of recent research addressing BTT estimation using general traffic flow. This gap has also been noted in another recent literature review on the factors influencing public transport travel time [6].

### 2.1 Factors influencing BTT in mixed-traffic corridors

The Transit Capacity and Quality of Service Manual (TCQSM [57]), and the Highway Capacity Manual (HCM [56]), provide foundational frameworks for understanding the sources and impacts of delays on BTT. The TCQSM distinguishes two sources of bus delay: (1) delay associated with bus stops, and (2) delay related to the bus facility. An estimated BTT rate is determined in this manual based on stop spacing, bus’s running speed between stops, and delays owing to mixed traffic and traffic signals. Similarly, the HCM considers several factors that affect bus speed, including operations, vehicles, passengers, and roadway characteristics.

Several studies have examined the combined impact of some of the aforementioned factors on BTT, particularly the relationship between BTT and general traffic. Levinson [34], studied transit speeds, dwell times, and delays based on surveys conducted in five U.S. cities, finding that general traffic moved 1.4 to 1.6 times faster than transit. His study also showed that reducing the number of stops per mile from 8 to 6, with a 15 s dwell time per stop, could decrease travel time by 20%. Jacques and Levinson [24], also studied the relationship between BTT rates and stop frequency, dwell time, and traffic conditions (congestion, right turns, and traffic signals) to estimate time savings from an exclusive bus lane installation.

McKnight et al., [41] studied the penalty of traffic congestion on BTT in northern New Jersey, U.S.A., analysing 690 field records (bus trips on one route segment). Several regression models were tested, and the model chosen to estimate BTT considered the automobile travel time per mile, passenger boardings per mile, and bus stops per mile. The results revealed that each boarding increased the BTT per mile by 3.6 s, and stopping at a bus stop added 18 s. Tirachini [54], analysed urban BTT in Sydney, Australia, using MLR models, finding an average stopping bus delay of 16.8 s per stop and an extra 6.7 s per passenger.Mazloumi et al., [38] developed an MLR model to study the factors that cause travel time variability (TTV) in public transport in Melbourne, Australia. The explanatory variables were land use, delay of scheduled departure, number of traffic signals and bus stops, and section length. Results showed that each stop increased TTV by 13%, while section length had the greatest positive impact, increasing TTV by 50% per additional kilometre. In El-Geneidy et al., [17], each extra kilometre added 37.51 s to segment travel time, and each stop sign 15.80 s.

Pu et al., [48] initially considered the number of lanes and bus stop types of urban street segments to estimate the bus–automobile speed relationship using buses as speed probes. However, they were removed from the final model due to their not significant effects.

Some of the segments analysed in McKnight et al., [41] had kerbside parking lanes, but their effect was not considered in the model. Despite its potential influence on network traffic flow and congestion [10, 21, 60], kerbside parking has not been explicitly incorporated as an explanatory variable in existing works.

Abdelfattah and Khan [1], simulated three network configurations in Ottawa-Carleton, Canada, to evaluate their impact on bus delays. The outcomes contributed to developing regression-based models, validated with actual field data, showing key delay factors including link length, the number of bus stops, and the efficiency ratio of moving to total time.

### 2.2 General traffic conditions in BTT studies

Almeida et al., [3] employed a Generalized Linear Model (GLM) to analyse the influence of several urban factors on bus speed in Porto, Portugal, such as the number of lanes, bus lane presence, land-use, bus stops per km, and ($^*_1$) Abdelfattah & Khan (1) also used the variable M/T (bus efficiency ratio), defined as the ratio between moving time under free-flow conditions to the actual total time.

**Table 1** Explanatory variables, data sources, and methodologies used to model bus travel time, travel time variability, and running time in existing studies that incorporate traffic data as a variable

| Study | Location | Corridor characteristics | Traffic data | Passenger activity | Traffic signal information | Weather | Stop details | Schedule adherence | Time periods | Direction | Land Use | Transit data source | Traffic data source | Model |
|---|---|---|---|---|---|---|---|---|---|---|---|---|---|---|
| Levinson [34], | U.S. cities | | ✗ | | | | ✗ | | ✗ | ✗ | ✗ | Field measures | Field data/BTO | Descriptive analysis |
| Abdelfattah and Khan [1], | Ontario, Canada | ✗ | ✗$^*_1$ | | | | ✗ | | | | | Field data/Simulation | Field data/Simulation | Regression |
| McKnight et al., [41] | New Jersey, U.S. | | ✗ | ✗ | ✗ | | ✗ | | ✗ | | | Field data/GPS | Field measures | Regression |
| Slavin et al., [53] | Portland, Oregon | | ✗$^*_2$ | ✗ | ✗ | | ✗ | | ✗ | ✗ | | AVL/APC | SCATS | Regression |
| Birr et al., [8] | Tri-City, Poland | ✗ | ✗ | | | | ✗ | | | | | Field measures | Field measures | Regression |
| Feng et al., [18] | Portland, Oregon | ✗ | ✗ | ✗ | ✗ | | ✗ | ✗ | ✗ | | | AVL/APC | SCATS | Regression |
| Montero-Lamas et al., [45] | A Coruña, Spain | | ✗ | ✗ | | ✗ | | | | | | Operator Company | ILDs/BS | Regression |
| Chien et al., [14] | New Jersey, U.S. | ✗ | ✗ | ✗ | | | | | | | | Field data/Simulation | Field data/Simulation | Artificial Neural Network |
| Mazloumi et al., [37] | Melbourne, Australia | | ✗ | | | ✗ | | ✗ | | | | GPS | SCATS | Artificial Neural Network |
| Mazloumi et al., [39] | Melbourne, Australia | | ✗ | | | ✗ | | ✗ | | | | GPS | SCATS | Artificial Neural Network |
| Mazloumi et al., [40] | Melbourne, Australia | | ✗ | | | ✗ | | ✗ | | | | GPS | SCATS | Artificial Neural Network |
| Comi et al., [16] | Rome, Italy | | ✗ | | | | | | | | | AVL | AVC | Time series |

($^*_2$) Dummy variable related to SCATS installation AVL = Automatic Vehicle Location; APC: Automatic Passenger Counter; SCATS = Sydney Coordinated Adaptive Traffic System; AVC = Automatic Vehicle Counter;ILD = Inductive loop detectors; BS = Bluetooth Sensors; BTO = Bureau of Traffic Operations traffic lights per km. Furthermore, time-related categorical variables were included as proxies for unavailable traffic data. Results showed that implementing bus lanes across all segments could increase bus speed by nearly 10%.

Qi et al., [49] proposed a regression analysis to predict inter-stop BTT in Harbin, China, considering factors such as neighbouring stop distance, bus speed, traffic signal timing, signalized intersections, and traffic volume at intersections. However, similar to Almeida et al., [3], the study used time-period categories as proxies for traffic volume.

Bajčetić et al., [6] analysed driving time characteristics in urban transit systems in Belgrade, Serbia, incorporating a wide range of operational and structural variables. Structural factors included stop-to-stop distance, route type, presence of parking, road width, and both signalized and unsignalized intersections. The study used time-period categories as proxies for traffic conditions.

Ukam et al., [58] examined the factors affecting paratransit travel times in Kumasi, Ghana, incorporating a Recurrent Congestion Index (RCI) as a proxy for traffic conditions. The RCI, defined as the ratio of median speed to free-flow speed, effectively captured congestion levels and demonstrated a significant impact on travel times. The study also analysed other independent variables, including dwell time, signal delays, route deviations, boardings, alightings, and time periods, all of which contributed to variations in travel time at both the route and segment levels.

Birr et al., [8] conducted field observations to gather data for the implementation of an urban traffic control system in Tri-city, Poland, recording travel times between intersections, vehicle occupancy, the number of stops and their causes, and the time required to service each stop to develop a regression model. The results showed that serving a bus stops accounted for the largest share of stop causes (over 50%), followed by traffic lights (30%) and congestion (less than 10%).

Although some of the mentioned studies have considered general traffic, none have incorporated real-world, automatically collected traffic data that coexisted with each bus trip. This limitation is relevant for long-term BTT predictions, which are essential for strategic transit planning. In many cases, the exact traffic conditions sharing the corridor with each bus trip remain unknown, preventing a complete understanding of the transit operational context.

In this regard, Mazloumi et al., [37, 39, 40], advanced the field by integrating real-world traffic flow data from Sydney Coordinated Adaptive Traffic System (SCATS) loop detectors at signalised intersections. Mazloumi et al., [37] highlighted that, aside from two simulation-based studies [1, 14], no prior research had used real-world traffic flow data for BTT estimation. They incorporated traffic-related variables such as traffic counts and degree of saturation aggregated over 15-min intervals to predict average BTT and its variability. However, Mazloumi et al., [37] suggested that incorporating passenger demand data could further enhance prediction accuracy. Slavin et al., [53] also used SCATS data to evaluate transit performance both before and after SCATS implementation, including passenger activity (ons, offs, lifts), stops, and priority measures as predictors. However, the SCATS system was modelled as a dummy variable.

Following these studies, Feng et al., [18] investigated the joint effects of real-time traffic data and corridor-specific characteristics on BTT in Portland, Oregon. They grouped variables into travel impedance (e.g., traffic volume and peak times), signal delay (e.g., red light durations), passenger activities (e.g., boardings and alightings), and segment characteristics (e.g., stop location relative to intersections). Their regression models revealed that real-time traffic volume, aggregated in 15-minute intervals, accounted for a substantial portion of TTV, particularly during peak hours.

In a recent study, Montero-Lamas et al., [45] analysed the influence of traffic time, accumulated rainfall, bus patronage, traffic flow, and occupancy on BTT along a 2.5 km corridor in A Coruña. Their MLR analysis revealed that each additional corridor boarding would increase BTT by over 4 s. The study found that passenger boardings had a comparable impact to three traffic-related variables aggregated in 3-minute intervals.

### 2.3 Modelling techniques for BTT forecasting

Various methods have been used to estimate and predict BTT, including simulation [1, 14], regression-based models [8, 18], and ML techniques [40]. Discrete choice models have also been applied in related research; however, their primary use is typically associated with categorical outcomes rather than continuous travel time prediction. Common simulation approaches in the literature, while insightful, often do not fully account for the variability inherent in real-world traffic conditions and corridor configurations, as they are typically not grounded on detailed observations and local data circumstances. In contrast, automatic collection systems provide real-world information regarding traffic flow, bus and traffic times, and transit patronage. This data wealth allows the development of different approaches to process and analyse the combined influence of dynamic and static variables on BTT.

Some approaches rely solely on bus-specific data—such as historical trip records, APC (Automatic Passenger Counting), GPS, or AVL (Automatic Vehicle Location) data—to predict travel and arrival times [5, 12, 13, 52, 62]. Following this approach, Comi and Polimeni [15], developed a time series-based predictive model using automated vehicle monitoring data from three bus routes in Rome and Lviv. They applied ANN to improve forecast accuracy and found that BTT correlated more strongly with traffic congestion than city size. However, they noted that their study may have overlooked other influential factors.

Several studies provide typologies of BTT forecasting methods; for instance, Bai et al., [5] categorised these methodologies into historical average models, regression techniques, ML models, Kalman filter models, and dynamic approaches. Some studies also integrate hybrid methods [2] or time series analysis [32], with the latter sometimes grouped with regression under statistical models [31]. Among advanced ML techniques, SVR and ANN stand out as key approaches for BTT prediction.

Bin et al., [7] developed SVR models to predict BTT on a route in Dalian, China, using three key variables: segment, current segment travel time, and latest next segment travel time. Their study highlighted SVR’s potential for accurate bus arrival forecasting, though further research is needed on input variable selection and real-time traffic data. They also compared SVR and ANN models, finding that SVR generally outperformed ANN with a 5–7% improvement in prediction accuracy. Furthermore, they attempted a comparison between SVR and a simple regression model, but regression results were excluded due to its weak statistical properties.

Mazloumi et al., [37] developed two ANN models to predict both the average and variance of BTT. Moreover, Mazloumi et al., [39] applied ANN models using the variables listed in Table 1 to predict BTT.

Mendes-Moreira et al., [42] analysed long-term BTT prediction on a single route in Porto. They applied PPR (Projection Pursuit Regression), SVR, and RF, emphasising pre-processing tasks, and focusing on four key factors: departure time, weekday, day of the year, and day type. RF stood out for its competitive performance, requiring no pre-processing.

The increasing availability of data from AVL and APC systems has enhanced BTT studies [16]. Real-time data plays a key role in intelligent public transport systems [36], with traffic monitoring technologies like inductive loop detectors (ILDs) providing real-time occupancy, traffic flow, and vehicle speed data for BTT prediction [39]. Other data sources include mobile phone geolocation [35]. Bluetooth sensors detect active signals from passing vehicles, helping analyse bus–traffic interactions and refine BTT and speed predictions [22, 23, 29, 30, 51].

As has been shown, a broad range of modelling approaches can be implemented to analyse the combined influence of dynamic and static predictors on BTT. While MLR is useful for interpretability, ML approaches—such as ANN, SVR, and RF—may achieve higher predictive accuracy by capturing complex, non-linear relationships.

From a general perspective, Meyer et al., [43] reported that ANN, SVR, RF, and PPR outperformed MLR in various generic datasets. In the bus arrival time prediction field, Yu et al., [61] compared MLR with SVR, ANN, and k-nearest neighbours (k-NN) and found that MLR often performed worse, although differences were not statistically significant; however, their predictors were primarily based on travel times of other buses, and the setting differs from corridor-based BTT prediction. Similarly, Ashwini et al., [4] compared linear and non-linear models (including MLR, SVR, k-NN, and RF) but relied on a limited set of temporal predictors (day-of-week, departure time, and direction).

### 2.4 Research gap and contribution of this study

This study advances the field of BTT prediction by implementing a novel multisource big data approach, integrating an unprecedented range of predictors. It processes over 20 million data points from ILDs, Bluetooth sensors, and traffic management systems, combined with manually collected static data. Unlike most prior research that focuses on time-of-day variations or peak vs. non-peak hours, this study examines real-time general traffic conditions that coexist with each bus trip. Its high granularity of dynamic data surpasses previous studies, and it introduces two underexplored static corridor variables. Notably, it is the first study to analyse kerbside parking lanes as an interacting factor with traffic flow and to explore how the percentage of single-lane corridors influences the impact of general traffic on BTT, introducing novel interactions into predictive modelling framework.

This research employs MLR to quantify the impact of each predictor, including traffic flow, on BTT in mixed-traffic corridors, comparing its validated findings with advanced ML models (ANN, SVR, and RF). There is a lack of such comparisons in the literature for this specific problem. The results, which deviate from conventional expectations, highlight potential limitations of ML methods in some mixed-traffic contexts. Beyond methodological insights, this study has significant practical implications for transit planning. Its predictive framework enables bus speed forecasting under varying traffic conditions and corridor modifications (e.g., speed limits, lane changes). Moreover, it extends to estimating BTT in corridors not yet served by buses, supporting strategic planning and operational decisions in transit networks.

## 3 Methodological framework

This section outlines the models used in the study, highlighting their strengths and weaknesses. The selection of MLR, ANN, SVR, and RF models was driven by the need to compare traditional linear analysis with more complex techniques that have the potential to capture intricate patterns in the data.

### 3.1 Multiple linear regression (MLR)

The MLR model is established as the baseline. Despite being simpler than modern statistical learning approaches, it remains widely used due to its interpretability, allowing for the quantification of variable impacts on the dependent variable. However, it has limitations, such as assuming linearity and being susceptible to multicollinearity [25].

### 3.2 Support vector regression (SVR)

This model extends the concept of Support Vector Machines from classification to regression tasks. SVR was initially formulated by Müller et al., [46] with subsequent modifications introduced by Chang and Lin [11]. Instead of minimizing the sum of squared residuals like traditional regression methods, SVR introduces a tolerance margin ($\varepsilon$), allowing errors within this range to be ignored. This is achieved by fitting a tube of radius $\varepsilon$ around the hyperplane and minimizing an objective function that balances model complexity and prediction accuracy.

SVR, like almost every ML algorithm, is sensitive to parameter selection; therefore, the model selection process can be challenging. In addition, training an SVR model for large dataset can be computationally demanding [59]. As other ML methods, its interpretability is difficult compared to MLR [26].

### 3.3 Artificial neural networks (ANN)

Artificial Neural Networks are among the most widely used algorithms within the family of ML methods, due to their capacity as powerful universal function approximators. They use an input vector to construct linear or non-linear functions for predicting a response variable. They process input data through multiple hidden layers to capture complex patterns. Unlike other non-linear models, ANNs consist of structured layers of interconnected neurons, inspired by biological neural networks.

In a feed-forward ANN, also known as a multilayer perceptron (MLP), input features pass through a set of hidden layers where weighted connections determine their influence and relationships. The activation function of each processing node, or neuron, introduces flexibility, enabling the model to learn complex relationships. The final output is a weighted combination of hidden layer activations.

Despite their power in modelling non-linear relationships, ANNs are prone to overfitting, requiring careful parameter tuning. Furthermore, their black-box nature limits interpretability, making it challenging to understand how predictions are made. Advanced discussions can be found in works such as Goodfellow et al., [20] and Lecun et al., [33].

### 3.4 Random forest (RF)

RF is an ensemble learning method based on decision trees, used for both classification and regression tasks. By combining multiple decision trees, RF improves predictive accuracy and reduces overfitting. RF introduces randomness by selecting a random subset of predictors at each node for splitting, rather than considering all predictors. This approach reduces the correlation between trees, leading to greater diversity and improved robustness. By averaging predictions from uncorrelated trees, RF significantly lowers variance and enhances reliability [27].

Although RF is highly effective in classification tasks, its performance in regression can be slightly less pronounced. Despite its advantages, RF requires careful tuning of hyperparameters such as the number of trees and selected predictors per split.

By employing this set of models, we aim to conduct a comparison to identify the modelling approach that most effectively aligns with the attributes of our case study dataset (see Sect. 4). The evaluation of these models relies on their explanatory capacity, which is assessed through the train/test split method. This approach ensures the robustness and generalizability of our findings to new independent data. A key innovative element of this study is the comparison of interpretable regression and ML methods under a consistent modelling and validation framework. This approach ensures the robustness and generalizability of our findings to new independent data.

## 4 Case study

Our methodology to predict BTT was applied in the city of A Coruña (Spain). Given the impact of COVID-19 on worldwide transit use [44, 47, 55], 2019 data were selected for analysis. A large amount of data from the first half of 2019 were studied, focusing on four relevant corridors: Ronda de Outeiro, Ronda de Nelle, Avenida de Finisterre, and Paseo Marítimo.

The corridors were selected based on the simultaneous availability of a bus line, ILDs to acquire traffic flow rate (TF_R), and Bluetooth detectors to obtain general traffic time (GTT). Table 2 summarises corridor characteristics, while Fig. 2 displays photos, bus stop locations, and analysed directions.

Ronda de Outeiro is a significant outer ring road in the A Coruña urban area characterised by its high population density and proximity to an important industrial zone. Ronda de Nelle, a parallel inner ring road, runs through a residential area. Paseo Marítimo follows the city's promenade, linking exit routes with the Old Town. Avenida de

**Table 2** Summary of corridors' characteristics

| Corridor Characteristic | Ronda de Outeiro | Ronda de Nelle | Avenida de Finisterre | Paseo Marítimo |
| --- | --- | --- | --- | --- |
| Signalised intersections | 20 | 13 | 13 | 9 |
| Non-signalised intersections | 10 | 11 | 3 | 9 |
| Signalised crosswalks with no nearby intersections | 5 | 4 | 1 | 8 |
| Lane bus stops | 7 | 5 | 2 | 4 |
| Bay bus stops | 3 | 2 | 4 | 3 |
| Bus stops/km | 3.74 | 3.77 | 3.04 | 3.24 |
| Total corridor length (m) | 2,448 | 1,923 | 1,383 | 2,048 |
| Percentage of corridor with one-lane section (%) | 0.00 | 12.12 | 72.31 | 0.00 |
| Percentage of corridor with two-lane section (%) | 68.67 | 80.60 | 16.63 | 100 |
| Percentage of corridor with three-lane section (%) | 31.33 | 7.28 | 11.06 | 0.00 |
| Percentage of corridor with a kerbside parking lane (%) | 38.63 | 16.02 | 16.09 | 12.89 |
| Number of Bluetooth sensors | 4 | 4 | 3 | 3 |
| Bus line number | 14 | 12 | 20 | 3 A |

Finisterre runs from an industrial to a commercial zone in the city centre making it a high-traffic corridor. Unlike the other corridors, a large percentage of its length consists of a single mixed-traffic lane.

## 5 Data collection and variable description

To achieve the aim of this study, we model bus travel time rate (BTT_R) as a function of predictors related to general traffic, transit operations, and corridor characteristics, using MLR, ANN, SVR, and RF. Two modelling settings are considered: corridor-specific models and a joint analysis pooling observations across corridors, which also enables the inclusion of static corridor characteristics. Table 3 summarises the variables. The following paragraphs define the dependent variable and then describe the dynamic and static explanatory variables.

### 5.1 Bus travel time rate

The dependent variable (BTT_R) is defined as bus travel time normalised by corridor length (s/km). BTT is obtained from the Compañía de Tranvías de La Coruña (CTC) transit management system as the difference between the arrival times at the first and last stops of each corridor for each bus trip on the selected lines.

### 5.2 General traffic time rate

Bluetooth sensors installed throughout the city (Fig. 3) detect active Bluetooth devices and record anonymised GTT at 3-min resolution. These data were provided by A Coruña City Council after a cleaning process. The Bluetooth data-collection system divides each corridor into several physical segments, hereafter referred to as “vectors”. Each pair of consecutive Bluetooth sensors defines one vector (Fig. 4). For each bus trip, GTT was calculated for each vector as the average of the 3-min observations overlapping the time window in which the bus travelled along that vector. Total corridor GTT was then obtained by summing the corresponding vector travel times along the corridor. Finally, GTT was normalised by corridor length to define the general traffic time rate, GTT_R (s/km). Figure 4 summarises the processing workflow in a generic corridor.

### 5.3 Average number of boardings per bus stop

Passenger activity is represented through boardings, as alightings are not recorded in regular bus systems. AV_SP is defined as the average number of boardings per bus trip and stop within the corridor (boardings/stop). Higher boardings increase dwell time and bus occupancy, raising the likelihood of additional and prolonged bus stops, thereby increasing BTT. Patronage data were obtained from CTC for each of the 18,530 bus trips, and bus stops per corridor (Fig. 2) were taken from the CTC website.

### 5.4 Traffic flow rate

The TF_R data were acquired from ILDs placed throughout the city (Fig. 3) and provided by A Coruña City Council at 1-min resolution. The variable was computed for each vector (segment) for the 1-min periods when a bus travelled along that vector (Fig. 4). Corridor TF_R was then calculated as the average value along the corridor of average values of each vector where an ILD was installed.

### 5.5 Static variables

In addition to the dynamic variables we considered static predictors, including: bus stops per corridor length (stops/km, BS_KM), percentage of corridor length with one mixed-traffic lane (OLP), percentage with a kerbside parking lane (PP), and total intersections per corridor. The last three variables capture corridor configuration characteristics. Figure 5 illustrates the relationship between BTT_R and independent dynamic variables for each corridor, as well as the relationship among the dynamic variables themselves. Ronda de Nelle and Ronda de Outeiro exhibit similar patterns due to their shared characteristics, while Avenida de Finisterre shows distinct trends, with higher GTT_R and BTT_R.

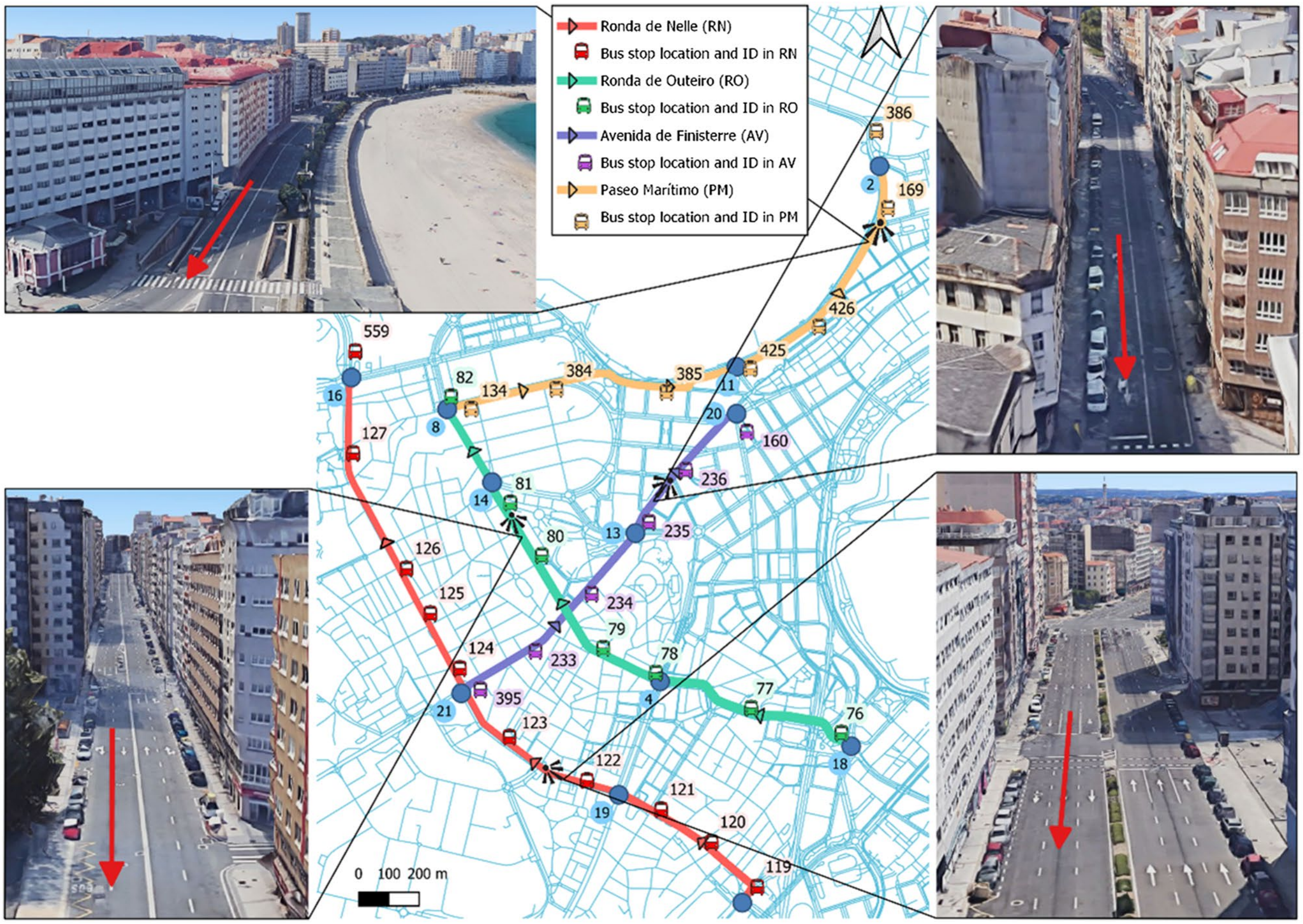

**Fig. 2** Bus stop situations and locations and directions of corridors studied. Source: Background image © OpenStreetMap contributors

**Table 3** Definitions of studied variables

| Abbreviation | Definition |
| --- | --- |
| *(a) Dependent variable* | |
| BTT_R | Bus rate (s/km): bus travel time divided by distance between corridor’s extreme stops |
| *(b) Independent variables used in models* | |
| GTT_R | General traffic rate (s/km): general traffic travel time divided by distance between corridor’s extreme Bluetooth sensors |
| AV_SP | Average number of boardings/bus stop belonging to a corridor |
| TF_R | Traffic flow rate (veh/h) |
| BS_KM | Number of total bus stops per corridor divided by corridor length (stops/km) |
| PP | Percentage of corridor length with a kerbside parking lane |
| OLP | Percentage of corridor length with one mixed-traffic lane |

## 6 Model fitting

The models described in Sect. 3 were applied to two distinct datasets. The first dataset focuses on four individual corridors (Fig. 3), analysed independently; these are referred to as “models per corridor”. The second dataset aggregates all available data, including both dynamic and static variables, to conduct a collective analysis; the models applied in this context are named as “joint models”.

Models per corridor were developed using GTT_R, TF_R, and AV_SP as explanatory variables. In addition to the variables related to general traffic and transit, BS_KM, PP and OLP were considered in the joint models. The last two variables related to the physical characteristics of a corridor were included as interactions with the traffic flow rate (PP: TF_R) and general traffic rate (OLP: GTT_R). These corridor variables and the number of bus stops per kilometre were selected because they provided the most explanatory capacity by themselves. Joint model corresponding to MLR equation is shown as follows:

$$
\begin{aligned}
& BTT_R = Const + \beta_{BS_KM} \cdot BS_KM + \beta_{AV_SP} \cdot AV_SP + \\
& \left(\beta_{TF_R} + \beta_{PP:TF_R} \cdot PP\right) \cdot TF_R + \left(\beta_{GTT_R} + \beta_{OLP:GTT_R} \cdot OLP\right) \cdot GTT_R
\end{aligned}
$$

In this Equation, the number of stops per kilometre (BS_KM) modifies the intercept of the model, and the percentage of the corridor length with a kerbside parking lane (PP) modulates the influence of the TF_R, whereas the percentage of the corridor length with one mixed-traffic lane (OLP) modifies the influence of the GTT on the BTT rate.

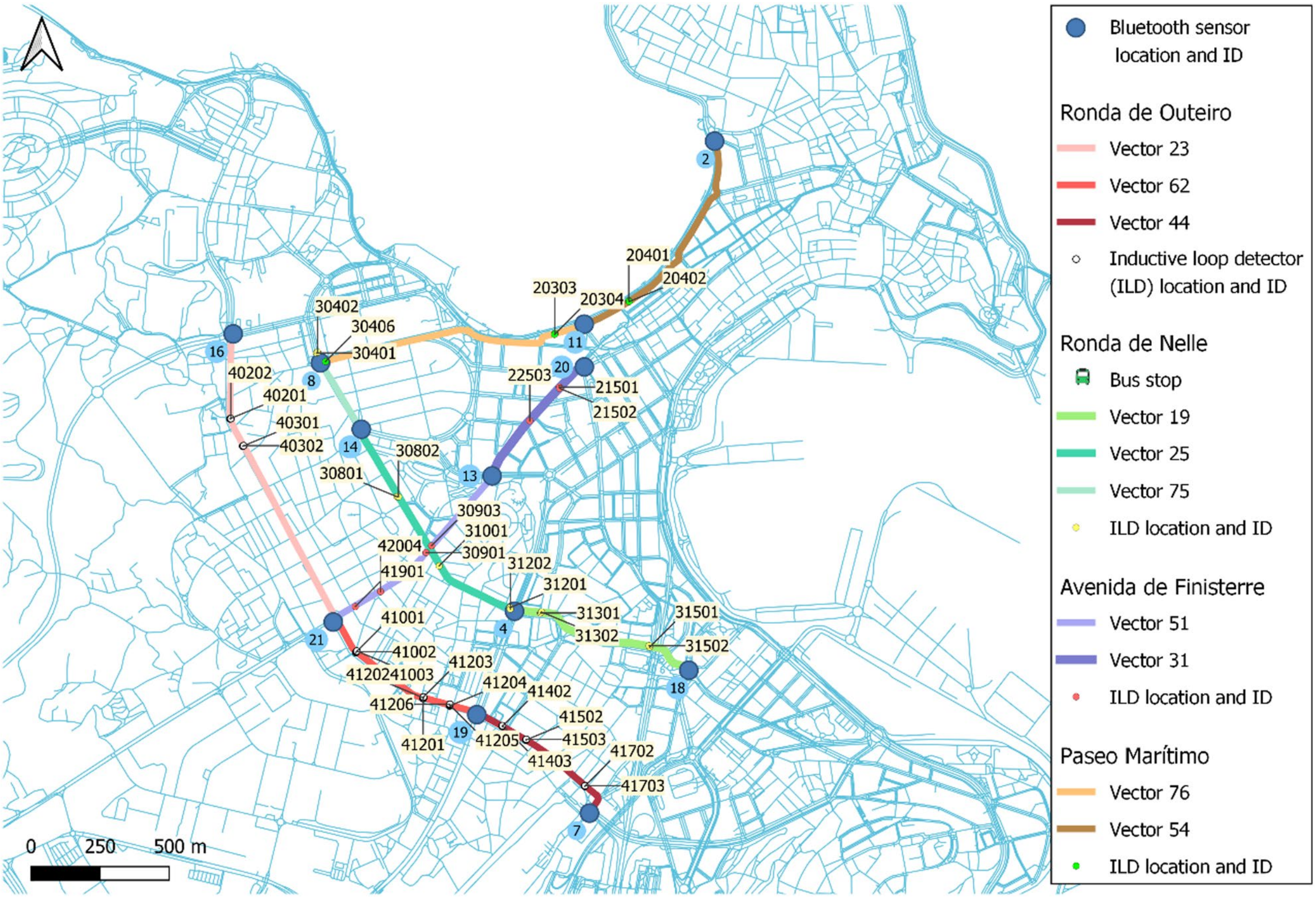

**Fig. 3** Bluetooth sensors, vectors, and ILDs in each corridor

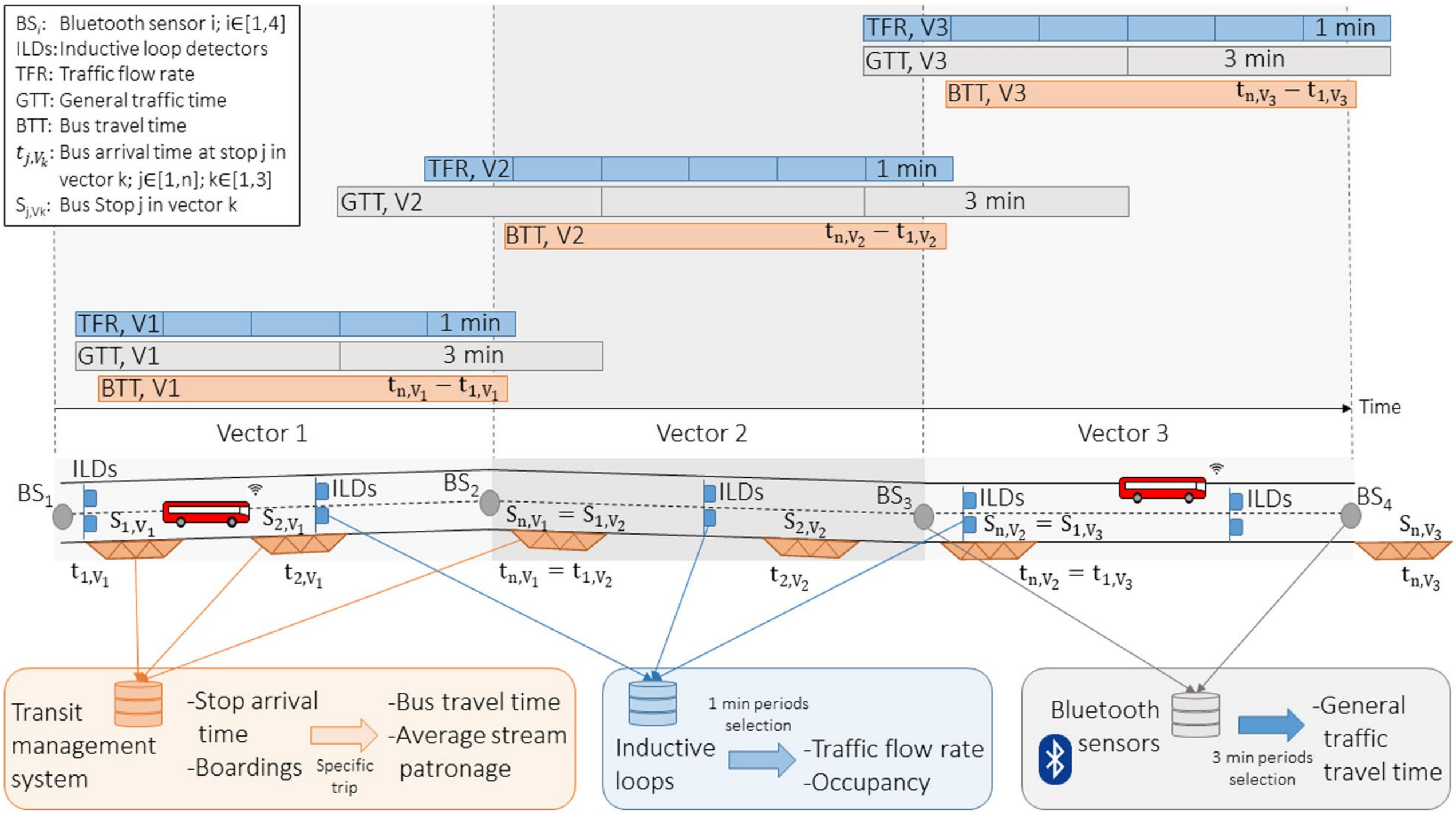

**Fig. 4** Data processing in a generic corridor with three vectors

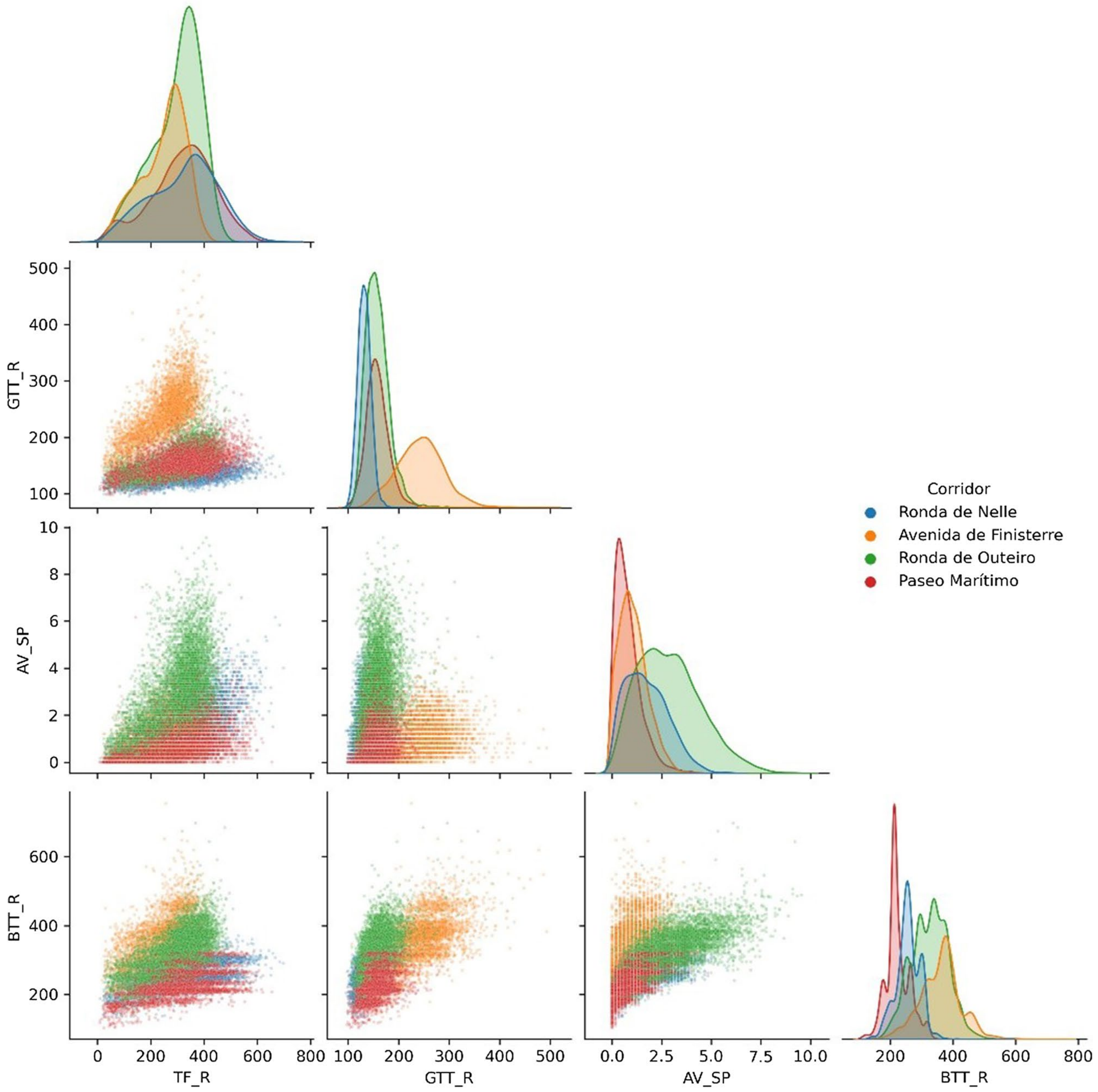

**Fig. 5** Scatter plot matrix of variables considered per corridor

For each of the corridors studied, a data cleaning process was performed to eliminate erroneous values and bus trips in which data (such as arrival times at stops and TF_R values) were not available, as well as isolated outliers. Furthermore, specific days and periods were also removed owing to sporting and cultural events, street works, and maintenance, which might bias the results obtained as they affect street capacity and may cause exceptional bus route changes. More than 45 million initial data points were processed to calculate the considered variables. The summary statistics of the dynamic variables studied for each corridor and for the combination of data for the four corridors (joint models) are listed in Table 4.

To ensure the robustness and generalizability of our predictive models and guarantee full temporal independence between training and test sets, we employ a chronological train/test split approach for validation. Specifically, the first five months of observations are used exclusively for training, while the final month is reserved for testing. All models were implemented using Python. For the RF, ANN, and SVR models, hyperparameter tuning (with cross-validation) was conducted to select the optimal values, improving the model's performance and preventing overfitting. For ANNs, this involved optimizing parameters with the activation function set to tanh, after data normalisation. The MLR analysis was conducted using the Ordinary Least Squares method, employing Heteroscedasticity and Autocorrelation Consistent (HAC) standard errors. For the SVR models, data normalisation was performed as recommended before training to model complex relationships.

**Table 4** Summary corridor statistics

| Corridor | | TF_R | AV_SP | GTT_R | BTT_R |
|---|---|---|---|---|---|
| Ronda de Outeiro | count | 6,739 | 6,739 | 6,739 | 6,739 |
| | mean | 295.544 | 2.912 | 157.634 | 325.279 |
| | std | 93.983 | 1.600 | 24.263 | 59.325 |
| | min | 23.926 | 0.000 | 101.504 | 147.632 |
| | max | 508.651 | 9.556 | 384.515 | 696.992 |
| Ronda de Nelle | count | 3,774 | 3,774 | 3,774 | 3,774 |
| | mean | 324.563 | 1.749 | 131.848 | 256.249 |
| | std | 126.435 | 1.080 | 12.826 | 37.975 |
| | min | 10.833 | 0.000 | 95.710 | 121.081 |
| | max | 697.000 | 6.167 | 229.485 | 574.595 |
| Paseo Marítimo | count | 3,891 | 3,891 | 3,891 | 3,891 |
| | mean | 320.523 | 0.796 | 157.735 | 222.900 |
| | std | 116.747 | 0.679 | 22.888 | 37.677 |
| | min | 10.000 | 0.000 | 98.003 | 103.364 |
| | max | 654.375 | 7.000 | 345.840 | 393.697 |
| Avenida de Finisterre | count | 4,126 | 4,126 | 4,126 | 4,126 |
| | mean | 247.333 | 1.064 | 242.768 | 360.252 |
| | std | 84.554 | 0.720 | 47.176 | 66.006 |
| | min | 18.000 | 0.000 | 107.140 | 126.824 |
| | max | 450.000 | 4.600 | 492.996 | 754.154 |
| Joint data | count | 18,530 | 18,530 | 18,530 | 18,530 |
| | mean | 295.965 | 1.819 | 171.360 | 297.509 |
| | std | 108.353 | 1.471 | 49.132 | 74.258 |
| | min | 10.000 | 0.000 | 95.710 | 103.364 |
| | max | 697.000 | 9.556 | 492.996 | 754.154 |

## 7 Results

The predictive models previously described were applied to both datasets, and the results are shown in Table 5, indicating the corresponding $R^2$ and Root Mean Square Error (RMSE) for each model and corridor. The highest values of train and test $R^2$ for each corridor, as well as lowest values of RMSE, are highlighted in bold. This study assesses the capability of these models —MLR, ANN, SVR, and RF— to predict the bus travel time rate (BTT_R) across four urban corridors, as well as in a joint model that incorporates both dynamic and static variables.

### 7.1 Models per corridor

When comparing the $R^2$ values for the test set across the four individual corridors, the results show no major differences between models. The SVR model yields the best performance for Ronda de Outeiro and Ronda de Nelle, while RF achieves the highest test $R^2$ for Paseo Marítimo. Notably, for Avenida de Finisterre, the MLR model shows the best fit. It is worth noting that for the train $R^2$ values, RF shows markedly higher values compared to the other models, but this is not reflected in the test results.

The best predictions are observed in Ronda de Outeiro, whereas Avenida de Finisterre shows the poorest performance, likely due to its distinct corridor configuration (Table 2). The MLR model is shown to be very competent, as it only has the lowest test $R^2$ value in one of the four corridors. The largest difference is 0.036 in test $R^2$ compared the RF model for Paseo Marítimo. Notably, the MLR model outperforms the ANN in three corridors, the RF in two, and the SVR in one.

When comparing the RMSE across the four corridors, which measures the average prediction error in the same units as the dependent variable (s/km), the RF model

**Table 5** Fitting results ($R^2$ and RMSE) for the MLR, ANN, SVR, and RF models

| | | | Train | | | | Test | | | |
|---|---|---|---|---|---|---|---|---|---|---|
| | | | **MLR** | **ANN** | **SVR** | **RF** | **MLR** | **ANN** | **SVR** | **RF** |
| **1. Models per corridor** | | | Variables: BTT_R ~ GTT_R + TF_R + AV_SP | | | | | | | |
| 1a | Ronda de Outeiro | $R^2$ | 0.624 | 0.618 | 0.641 | **0.731** | 0.684 | 0.667 | **0.685** | 0.679 |
| | | RMSE | 36.373 | 36.673 | 35.555 | **30.764** | 33.323 | 34.184 | **33.260** | 33.590 |
| 1b | Ronda de Nelle | $R^2$ | 0.434 | 0.437 | 0.462 | **0.608** | 0.470 | 0.469 | **0.478** | 0.478 |
| | | RMSE | 28.664 | 28.585 | 27.951 | **23.854** | 26.837 | 26.861 | **26.624** | 26.647 |
| 1c | Paseo Marítimo | $R^2$ | 0.488 | 0.492 | 0.511 | **0.655** | 0.425 | 0.448 | 0.457 | **0.461** |
| | | RMSE | 27.370 | 27.255 | 26.750 | **22.462** | 26.460 | 25.924 | 25.708 | **25.617** |
| 1d | Avenida de Finisterre | $R^2$ | 0.421 | 0.423 | 0.447 | **0.583** | **0.390** | 0.389 | 0.372 | 0.374 |
| | | RMSE | 50.641 | 50.538 | 49.469 | **42.944** | **49.563** | 49.615 | 50.274 | 50.218 |
| **2. Joint model** | | | Variables: BTT_R ~ TF_R + BS_KM + GTT_R + AV_SP + PP_TF_R + OLP_GTT_R | | | | | | | |
| Static and dynamic variables | | $R^2$ | 0.743 | 0.742 | 0.749 | **0.821** | 0.773 | **0.778** | 0.775 | 0.768 |
| | | RMSE | 37.633 | 37.673 | 37.133 | **31.426** | 35.481 | **35.109** | 35.402 | 35.918 |

**Table 6** Multiple linear regression results for the entire sample

| | | Const | TF_R | AV_SP | GTT_R | PP: TF_R | OLP: GTT_R | BS_KM | $N$ | $R^2$ |
|---|---|---|---|---|---|---|---|---|---|---|
| **Models per corridor** | | | | | | | | | | |
| 1a | Ronda de Outeiro | | | | | | | | 6,739 | 0.635 |
| | Coef | 137.181* | 0.177* | 17.851* | 0.531* | | | | | |
| | Std err | 4.328 | 0.008 | 0.360 | 0.033 | | | | | |
| | SC | | 0.281 | 0.481 | 0.217 | | | | | |
| 1b | Ronda de Nelle | | | | | | | | 3,774 | 0.443 |
| | Coef | 167.013* | 0.083* | 13.691* | 0.292* | | | | | |
| | Std err | 5.277 | 0.006 | 0.633 | 0.044 | | | | | |
| | SC | | 0.275 | 0.389 | 0.099 | | | | | |
| 1c | Paseo Marítimo | | | | | | | | 3,891 | 0.479 |
| | Coef | 126.750* | 0.078* | 24.835* | 0.327* | | | | | |
| | Std err | 3.790 | 0.006 | 1.082 | 0.027 | | | | | |
| | SC | | 0.240 | 0.448 | 0.199 | | | | | |
| 1d | Avenida de Finisterre | | | | | | | | 4,126 | 0.416 |
| | Coef | 185.476* | 0.200* | 22.699* | 0.417* | | | | | |
| | Std err | 5.374 | 0.015 | 1.239 | 0.030 | | | | | |
| | SC | | 0.256 | 0.248 | 0.298 | | | | | |
| **Joint model** | | | | | | | | | | |
| 2 | Joint model considering dynamic and static variables | | | | | | | | 18,530 | 0.748 |
| | Coef | -11.775 | 0.030* | 18.112* | 0.323* | 4.19E-03* | 4.06E-03* | 47.360* | | |
| | Std err | 13.140 | 0.007 | 0.307 | 0.018 | 3.24E-04 | 1.92E-04 | 3.756 | | |

** Coefficients are significant at the 99% level. Standard errors are heteroscedasticity and autocorrelation consistent (HAC)*

once again shows much better training RMSE values compared to the other models. However, this superiority does not hold for the test results, where it only achieves the best performance in Paseo Marítimo, and by a small margin, suggesting a tendency towards overfitting in the RF model. SVR performs slightly better in terms of test RMSE for the first two corridors, while, as with $R^2$, MLR yields the best test RMSE for Avenida de Finisterre. Avenida de Finisterre exhibits the highest RMSE across all corridors, while the lowest values are observed in Paseo Marítimo.

Besides the computational cost generated by more complex models, MLR stands out for its simplicity and interpretability. The difference between the RMSE obtained from the MLR model and the lowest RMSE achieved among all models across the corridors falls within a range of 0 to 0.843 s/km (that is, in no case the error exceeds 1 s/km).

Using MLR allows understanding the impact of each of these variables on BTT_R, thereby knowing how their variations in each corridor will affect the BTT. The results for the MLR models are presented in Table 6, including the standardized coefficients (SC). After calculating the variance inflation factor, it was confirmed that no multicollinearity problems existed in these models that could compromise their robustness.

The SC shown in Table 6 reflect that for a one standard deviation change in a variable, there is a variation in the dependent variable of SC times its standard deviation. In Ronda de Outeiro, Ronda de Nelle, and Paseo Marítimo, 50% of this variation corresponds to the influence of the variation of the traffic related variables (TF_R, GTT_R), and the other 50% corresponds to the influence of the variation of the internal transit variable (AV_SP). However, in Avenida de Finisterre, these values were 2/3 and 1/3, respectively. A variation in general traffic time rate (GTT_R) of 60 s/km results in an increment in BTT rate (BTT_R) between 17.5 and 31.9 s/km (6.83 and 9.78%), depending on the corridor and keeping the rest of the variables unaltered (using average values as a reference). Following this reasoning, an increase of 100 vehicles per hour in the TF_R will increase the BTT_R between 7.8 and 20.0 s/km (3.50 and 5.55%). As expected, the $R^2$ these models give us may be slightly overestimated due to using 100% of the data to train and predict.

## 7.2 Joint model

Table 5 also shows the $R^2$ results for the joint model case, considering static corridor characteristics as interactions. Results of the comparison among approaches are very similar to those for the models by corridor. In this case, a very comparable predictive capacity (test $R^2$) is evident for all models, with ANN being slightly superior, followed closely by SVR, MLR and RF.

The maximum difference among these 4 models regarding the test $R^2$ is just 0.01, so the values of all models are very close, around 0.77. This means that the independent variables analysed explain almost 77% of the variation in the BTT rate, the highest value achieved among all the developed models. Regarding the errors, ANN performs the lowest RMSE for the test set, closely followed by SVR, MLR and RF, in this order. The differences in test errors are less than 0.808 s/km.

Table 6 presents the coefficients for each variable derived from the MLR analysis. It is important to note that the interpretation of t-tests in models involving interactions requires careful consideration [9, 19]. Furthermore, the limited variability of corridor-level variables must be recognised, as these factors are observed across a small number of structural units. Despite this, all features under consideration, whether directly or through interactions, were found to be statistically significant at the points at which they were evaluated. According to the results of this case, if the percentage of length with a kerbside parking lane rises by an additional 10% (from 23.6% to 33.6%), the coefficient of TF_R increases by 0.04, and therefore the increment of bus rate owing to an increase of 100 vehicles/h changes from 12.4 s/km to 28.3 s/km. Similarly, the increase in the bus rate owing to an increase in the GTT_R of 60 s/km is 23.8 s/km at average values and 32.5 s/km if there is an additional 10% of one mixed-traffic lane percentage.

From these results, both from the corridor-specific and joint models, we can see how the outcomes obtained for our dataset with the MLR model are very competitive. While it does not yield the best values except in one corridor, it might be worth considering whether it is worthwhile to use more complex models for these cases due to the slight improvement in predictive capacity they provide to the detriment of its interpretability.

## 8 Discussion and limitations

This study introduces a novel approach to BTT prediction by incorporating multisource dynamic and static data with traffic variables aggregated at unprecedented 3- and 1-min intervals. As reviewed in Sect. 2, very few studies have considered automatically collected real-time traffic data, and those that have done so typically aggregate data at 15-minute intervals. In addition, previous research does not integrate the same combination of dynamic and static variables to estimate BTT.

The results of the corridor-specific models reveal that approximately half of the variation in BTT can be attributed to the influence of intrinsic bus activities, while the other half is related to general traffic in three out of four corridors. These findings are consistent with prior studies conducted in a similar context [45]. The results obtained by Birr et al., [8] from field data also attribute 50% of bus delays to serving a stop. Specifically, the impact of an increase in one average boarding per stop results, keeping the rest of the variables unaltered, in an increase in BTT_R of 22.7 s/km at Avenida Finisterre, equivalent to 6.3 s per stop. Across other corridors, the impact ranges between 4.4 and 8.5 s per stop. These results align with Tirachini [54], who reported an average delay of 6.7 s per boarding, and McKnight et al., [41], who found a delay of 3.6 s in BTT per mile per boarding in northern New Jersey. In the study by Feng et al., [18], one of the models showed that each additional passenger boarding increased bus arrival-to-arrival time by 3.4 s, assuming no changes to the other variables. The incorporation of static corridor characteristics in the joint model introduces new insights into the interactions between static and dynamic variables. For example, in comparison with the average-value results, an increase of one stop per kilometre raises the bus rate by 47.4 s/km, a result comparable to the findings of Tirachini [54], who reported an average delay of 16.8 s per additional stop.

Regarding the comparison between models, none of the three ML approaches has consistently proven to be preferable across all cases (in three cases SVR outperforms ANN, while RF is the best model for another case, and ANN for the joint model), nor do they show a substantial improvement relative to the MLR. The findings were found to be aligned with the observations made by Sapankevych and Sankar [50] who noted that neural networks, in comparison to SVR, are more susceptible to errors and have a higher tendency for overfitting or becoming trapped in local minima due to their extensive number of parameters. While SVR has been recognized for its accuracy in transportation-related applications, it cannot be conclusively stated that SVR consistently outperforms ANNs in all scenarios [28]. Furthermore, as Vrablecová et al., [59] highlighted, ANNs demand larger training datasets than SVR.

This study should be considered with certain limitations. The methodology relies on the availability of traffic data, specifically from Bluetooth sensors and ILDs, which may not be universally accessible. Although traffic-related variables could potentially be obtained from alternative data sources, the application of this model is limited to cities with similar traffic data. Furthermore, some factors were not considered in the model, such as passenger alightings, as they are not recorded by the bus operator in the case study city. Incorporating other variables, tailored to the specific characteristics and data availability of different urban contexts, could further enhance prediction accuracy. The corridor-level variables are estimated from a limited number of corridors. Therefore, their statistical significance should be interpreted with caution, and further research including a larger number of corridors would be required to obtain more robust estimates. While this paper compares MLR with ANN, SVR, and RF models, further exploration of other modelling approaches and adjustments could provide additional insights.

## 9 Conclusions

In many urban environments today, a large amount of traffic and transit data is routinely and automatically collected, enabling BTT prediction approaches that better reflect real operational conditions. These predictions support evidence-based decision-making and the prioritisation of interventions under constrained budgets. The framework proposed in this study facilitates transit planning by assessing how corridor changes may affect bus performance, and by supporting the appraisal of potential new corridors or stop additions using locally available data. The main practical implications of the case study are summarised below:

- Passenger activity and general traffic both influence BTT_R, indicating that operational measures and traffic/corridor interventions should be considered jointly in the models.
- Boarding-related dwell time is a highly relevant component of BTT_R, supporting measures that aim to reduce it for a given demand, such as stop design and placement, all-door boarding where feasible, and payment/validation strategies.
- The considerable influence of general traffic variables on the variability of BTT_R indicates that measures reducing bus exposure to mixed traffic (e.g., dedicated bus lanes, where feasible) are likely to enhance both travel time and service reliability.
- Corridor configuration can amplify traffic impacts on BTT_R, suggesting that kerbside space allocation and lane configuration should be considered alongside traffic management. Consequently, from a bus transit travel time perspective and according to the specific findings of this case, it would be preferable for lines to run through corridors without lateral parking lanes and with more than one lane for traffic.
- Interpretable models provide a practical and accessible basis for planning applications and offer transparency for scenario testing and decision-making.

By employing MLR, ANN, SVR, and RF models, this study has demonstrated the ability to predict BTT using dynamic variables like TF_R, GTT, and bus patronage. Corridor-specific models revealed that while predictive capacities vary across corridors, the four proposed models provide similar results in the test samples, despite the clear superiority of RF in the training samples. The joint model, incorporating both dynamic and static variables, demonstrated high effectiveness, yielding similar results across all models and outperforming the corridor-specific models with only dynamic variables.

However, the performance of ANN models was notably less effective than expected for corridor-specific models. Neural networks are particularly effective at detecting well-defined and recurring patterns in training data, implicitly grouping observations that share similar characteristics (e.g., weekdays vs. weekends or peak vs. off-peak periods). While this capability is generally advantageous, it can become limiting when the dataset contains multiple overlapping behavioral regimes, such as working vs. non-working hours or holiday vs. non-holiday conditions.

In such cases, the network tends to minimize overall prediction error across all detected groups, leading to predictions that approximate average representations of these patterns. In other words, the model tends to generalize rather than sharply distinguish between temporal contexts. Given the fine-grained variability of BTTs, this generalization may smooth out relevant differences and result in lower predictive performance than approaches that explicitly incorporate more precise temporal distinctions.

From the comparative analysis, it’s evident that the outcomes achieved with the MLR model are highly competitive. Given the marginal improvements in predictive accuracy offered by more complex models and the noted loss of interpretability, MLR emerges as a sufficient and preferable choice for making predictions in our case study. The variables considered explain a substantial portion of the variability in BTT, largely independent of the modelling technique used.

Regarding the impact of variables on BTT_R, the standardised coefficients from the MLR models show that traffic-related variables and average boardings per stop each account for half of the BTT rate variability. Moreover, incorporating corridor characteristics as interaction terms with dynamic variables provides additional insights. These results support the practical implications summarised in the bullet points above.

This study highlights the potential of leveraging available urban traffic data to improve transit systems. From the case study, it can be concluded that, taking in consideration the trade-off between complexity, interpretability, and predictive capacity, the MLR is the most adequate modelling approach. To corroborate these conclusions, it would be helpful to analyse more corridors with greater variability in their characteristics. The results of the application of this methodology in other cities, taking advantage of its transferability, could help to identify additional factors that may be relevant in other local contexts. Furthermore, future studies could also incorporate more complex models to verify that for this type of traffic datasets the MLR remains competitive, contrary to what might be expected.

**Acknowledgements**
The authors thank Concello da Coruña and Compañía de Tranvías de La Coruña for providing the data used herein. This work was funded by grants

PID2024-161111OB-I00, PID2021-128255OB-I00, RTI2018-097924-B-I00 and PRE2019-089651, funded by MICIU/AEI/https://doi.org/10.13039/501100011033 and by ERDF/EU and ESF/EU.

### Author contributions

Yaiza Montero-Lamas: Conceptualization; Data curation; Formal analysis; Investigation; Methodology; Resources; Software; Validation; Visualization; Writing - original draft. Alberto Fernandez: Conceptualization; Data curation; Formal analysis; Investigation; Methodology; Resources; Software; Validation; Visualization; Writing -Reviewing and Editing. Marcos Gestal: Conceptualization; Data curation; Formal analysis; Investigation; Methodology; Resources; Software; Validation; Visualization; Writing -Reviewing and Editing. Margarita Novales: Conceptualization; Data curation; Formal analysis; Funding acquisition; Investigation; Methodology; Project administration; Resources; Software; Supervision; Validation; Visualization; Writing -Reviewing and Editing. Alfonso Orro: Conceptualization; Data curation; Formal analysis; Funding acquisition; Investigation; Methodology; Project administration; Resources; Software; Supervision; Validation; Visualization; Writing -Reviewing and Editing.

### Funding

This work was funded by grants PID2024-161111OB-I00, PID2021-128255OB-I00, RTI2018-097924-B-I00 and PRE2019-089651, funded by MICIU/AEI/https://doi.org/10.13039/501100011033 and by ERDF/EU and ESF/EU.

### Data availability

Due to confidentiality issues, we cannot share the raw data of this study.

## Declarations

### Competing interests

No potential conflict of interest was reported by the authors.

## Publisher’s note